%% file: main.tex
\documentclass[10pt,twocolumn,letterpaper]{article}

\usepackage[pagenumbers]{cvpr}

\input{preamble}

\definecolor{cvprblue}{rgb}{0.21,0.49,0.74}
\usepackage[breaklinks,colorlinks,allcolors=cvprblue]{hyperref}
\usepackage{float}

\def\confName{CVPR}
\def\confYear{2027}

\title{P2Lane: Perspective-Guided Adaptive Polar Modeling for Monocular 3D Lane Detection}

\author{Runshuai Ge \qquad Zhihao Lai \qquad Jian Wang$^{*}$\\
School of Transportation, Southeast University, Nanjing 210096, China\\
Jiangsu Province Collaborative Innovation Center of\\
Modern Urban Traffic Technologies, Nanjing 210096, China\\
{\tt\small grs@seu.edu.cn \quad 230259424@seu.edu.cn \quad jianw@seu.edu.cn}\\
{\small $^{*}$Corresponding author}
}

\begin{document}
\maketitle
\input{0_abstract}
\input{1_intro}
\input{2_related_works}
\input{3_method}
\input{4_experiments}
\input{5_conclusion}
\input{6_llm_usage}
{
    \small
    \bibliographystyle{ieeenat_fullname}
    \bibliography{main}
}

\clearpage
\appendix
\input{X_suppl}

\end{document}

%% file: preamble.tex
\usepackage{cuted} 

\usepackage{currfile} 

\usepackage{caption}



%% file: 0_abstract.tex
\begin{abstract}
	Monocular 3D lane detection aims to recover the three-dimensional geometry of lane lines from a single front-view image. Although polar bird's-eye-view (BEV) representations naturally accommodate perspective imaging, existing methods largely overlook the non-uniform distribution of visual information induced by perspective projection, leading to suboptimal spatial discretization and feature modeling across distances. To address this issue, we propose P2Lane, a perspective-aware adaptive polar-coordinate framework for monocular 3D lane detection. Specifically, we first introduce perspective-aware positional encoding to establish geometric correspondences between image features and polar BEV coordinates. We then develop an adaptive radial discretization strategy that initializes learnable radial bins based on perspective-induced information density and optimizes them with a distribution constraint, enabling spatial sampling to adapt to distance-dependent visual information. Furthermore, we integrate polar feature sampling, adaptive angular aggregation, and instance-level lane queries to effectively capture lane geometry. Experiments on OpenLane demonstrate that P2Lane achieves an F1 score of \textbf{67.2\%}, outperforming the polar baseline by \textbf{5.0} percentage points, validating the effectiveness of perspective-aware adaptive polar modeling.
\end{abstract}

%% file: 1_intro.tex
\section{Introduction}
\label{sec:intro}

Monocular 3D lane detection aims to recover the three-dimensional geometry of lane lines in the ego-vehicle coordinate system from a single front-view image, serving as a fundamental perception task for autonomous driving~\cite{lanesurvey}. However, inferring 3D lane structures from monocular imagery remains challenging due to inherent depth ambiguity and perspective distortion. In particular, perspective projection induces a highly non-uniform distribution of visual information across depth: nearby lanes span broad image regions with rich visual cues, whereas distant lanes are foreshortened into narrow structures with sparse pixel support. Effectively modeling this distance-dependent visual evidence is therefore critical for accurate 3D lane reconstruction.
Existing approaches typically bridge front-view images and 3D space via bird's-eye-view (BEV) transformations or spatial query mechanisms~\cite{3dlanenet,persformer,bevlanedet,anchor3dlane,latr}. Despite steady progress, most methods discretize 3D space using uniform Cartesian grids, whose metric spacing fails to match the non-uniform sampling density of perspective images. To better align with camera-centric imaging geometry, recent work such as PolarLane~\cite{polarlane} introduces polar-coordinate BEV representations parameterized by radial distance and viewing azimuth.
Nevertheless, geometric coordinate alignment alone does not guarantee effective utilization of perspective-dependent visual evidence. Existing polar BEV pipelines still rely on static discretization schedules and fixed local aggregation patterns that overlook variations in visual information density. Equal radial intervals in 3D space correspond to vastly different image resolutions at near versus far ranges, while curved lanes, splits, merges, and partial occlusions frequently shift lane structures across neighboring viewing rays.
To address these limitations, we propose P2Lane, a perspective-aware adaptive polar-coordinate framework that injects perspective priors into both front-view feature encoding and polar spatial sampling. Our main contributions are summarized as follows. (i) We propose P2Lane, a perspective-aware adaptive polar-coordinate framework for monocular 3D lane detection that aligns spatial representation and sampling with the non-uniform distribution of perspective visual evidence. (ii) We introduce perspective-to-polar positional encoding and perspective-density-guided adaptive radial discretization, enabling end-to-end learnable radial boundaries that are regularized by the visual information density and require no per-frame boundary prediction. (iii) We develop an adaptive angular feature aggregation mechanism combined with instance-aware polar lane queries to model complex lane geometry across viewing directions. Experiments on OpenLane show that P2Lane reaches \textbf{67.22\%} F1, \textbf{+5.02} over PolarLane.

%% file: 2_related_works.tex
\section{Related Works}
\label{sec:related_works}

\subsection{Monocular 3D Lane Detection and View Transformation}

Lane detection in 2D image space has been extensively studied with segmentation-, anchor-, and detection-based formulations~\cite{scnn,lanenet,condlanenet}, while vanishing-point priors provide additional geometric guidance~\cite{vpgnet}. Monocular 3D lane detection seeks to reconstruct 3D lane geometry from a single front-view image without explicit depth sensors. Early methods such as 3D-LaneNet~\cite{3dlanenet} and Gen-LaneNet~\cite{genlanenet} project front-view features into BEV via inverse perspective mapping (IPM) under planar ground assumptions, which degrades on slopes and non-planar roads; homography-based cross-view segmentation~\cite{vpn} inherits the same planar assumption. Subsequent BEV-based approaches learn data-driven view transformations: PersFormer~\cite{persformer} introduces perspective Transformers alongside the OpenLane benchmark, while BEV-LaneDet~\cite{bevlanedet} maps features onto a unified virtual camera plane. These designs are closely related to the generic lifting-and-splatting~\cite{lss} and Transformer-based BEV construction~\cite{bevformer} paradigms, as well as to 3D position-embedding transformations~\cite{petr}. Alternatively, BEV-free frameworks such as Anchor3DLane~\cite{anchor3dlane} and LATR~\cite{latr} directly predict 3D lanes from front-view features using 3D spatial anchors or dynamic ground positional encodings. Anchor-free variants further remove predefined anchors~\cite{3dlaneplus}, geometry constraints have been exploited to jointly recover 3D lane shape and camera pose~\cite{geolane}, and channel-wise grouping explores sharing spatial evidence across queries~\cite{grouplane}. Recent studies further incorporate physical curve constraints (LaneCPP~\cite{lanecpp}), 2D lane priors (PVALane~\cite{pvalane}), and 3D keypoint connectivity (GLane3D~\cite{glane3d}). However, even with accurate cross-view geometric alignment, how spatial sampling resolution is allocated across distances remains underexplored.

\subsection{Query-Based Lane Instance Modeling}

Inspired by DETR~\cite{detr}, query-based architectures model lane instances holistically rather than predicting isolated points. In 2D lane detection, curve and sequence queries have likewise replaced dense per-pixel prediction~\cite{lstr,beziercurve}. CurveFormer~\cite{curveformer} and CurveFormer++~\cite{curveformerpp} represent 3D lanes as ordered curve queries and iteratively refine anchor points, with the latter adding temporal feature aggregation. LATR~\cite{latr} and Topo2D~\cite{topo2d} initialize 3D lane queries from 2D lane priors to enhance geometric and topological reasoning, while MonoUnc~\cite{monounc} combines curve- and point-level queries with local uncertainty estimation. In polar BEV space, effective query decoding relies heavily on how radial and angular features are sampled and aggregated prior to cross-attention.

\subsection{Polar Coordinates and Perspective-Aware Representations}

Unlike Cartesian BEV grids with uniform metric spacing~\cite{lss,bevformer}, camera-centric polar representations parameterize space by radial distance and viewing angle, naturally matching perspective imaging geometry. PolarLane~\cite{polarlane} introduces polar BEV representations to monocular 3D lane detection via polar geometric encoding and sliding stripe convolutions. Nevertheless, geometric alignment between polar axes and camera rays does not automatically adapt spatial discretization to distance-dependent pixel density, nor do fixed local convolutions accommodate curved lanes spanning multiple azimuths. In contrast, P2Lane leverages perspective information density to guide learnable radial discretization under distribution regularization and pairs it with adaptive angular aggregation for flexible multi-distance, multi-angle lane modeling. The same allocation principle appears outside 3D perception: when the cost of an error varies across the input, test-time compute is routed toward the costly cases~\cite{wen2026consequence}, and visual-token or sparsity budgets are best distributed according to where an error hurts most~\cite{wen2026tokens,zhan2026repairability,zhan2026sparsity}. P2Lane instantiates it geometrically, with the perspective density $I(r)$ as the cost signal and the bin widths as the allocation.

%% file: 3_method.tex
\section{Method}
\label{sec:method}

\subsection{Overview}
\label{sec:overview}
\begin{figure*}[t]
	\centering
	\includegraphics[width=\textwidth]{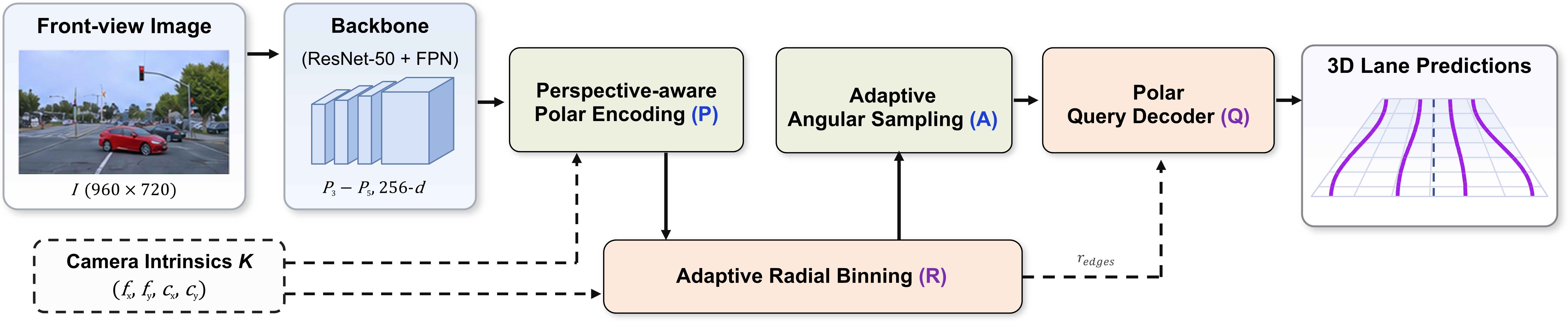}
	\caption{\textbf{Overall architecture of P2Lane.} Given a monocular front-view image, P2Lane extracts multi-scale features, injects perspective-to-polar geometric priors ($P$), samples polar BEV features via density-guided adaptive radial discretization ($R$), aggregates off-radial evidence via adaptive angular sampling ($A$), and decodes 3D lane instances with polar queries ($Q$).}
	\label{fig:pipeline}
\end{figure*}

Given a monocular front-view image $\mathbf{I} \in \mathbb{R}^{H \times W \times 3}$ and camera projection parameters, P2Lane predicts 3D lane instances $\mathcal{Y} = \{l_i\}_{i=1}^{N_l}$ with $l_i = \{\{(x_{ij}, y_j, z_{ij}, v_{ij})\}_{j=1}^{M}, c_i\}$, where $(x, y, z)$ denotes 3D ego-vehicle coordinates ($x$: lateral, $y$: longitudinal forward, $z$: vertical height), $\{y_j\}_{j=1}^{M}$ are fixed longitudinal anchors, $v_{ij} \in [0, 1]$ indicates visibility, and $c_i$ is the lane category. While outputs conform to Cartesian coordinates, P2Lane performs spatial reasoning in camera-centric polar coordinates:
\begin{equation}
	\begin{aligned}
		r &= \sqrt{x^2 + y^2}, &\quad \theta &= \operatorname{atan2}(x, y), \\
		x &= r\sin\theta, &\quad y &= r\cos\theta,
	\end{aligned}
\end{equation}
where $\theta = 0$ points straight ahead along the longitudinal axis, matching how image columns correspond to viewing rays with distance-varying visual support. Unlike prior polar approaches such as PolarLane~\cite{polarlane} that rely on hand-crafted static radial grids and rigid strip convolutions, P2Lane introduces differentiable density-guided radial discretization, continuous deformable angular aggregation, and ray-consistent 3D supervision.
As illustrated in Fig.~\ref{fig:pipeline}, P2Lane comprises four stages: (1) a backbone and FPN extracting multi-scale front-view features; (2) a perspective-to-polar positional encoder injecting camera-aware geometric cues; (3) a perspective-density-guided radial discretization and adaptive angular aggregation module constructing expressive polar features; and (4) an instance-aware polar lane decoder predicting lane geometry, visibility, and categories.
\subsection{Perspective-to-Polar Positional Encoding}
\label{sec:pos_encoding}
\begin{figure}[t]
	\centering
	\includegraphics[width=0.96\columnwidth]{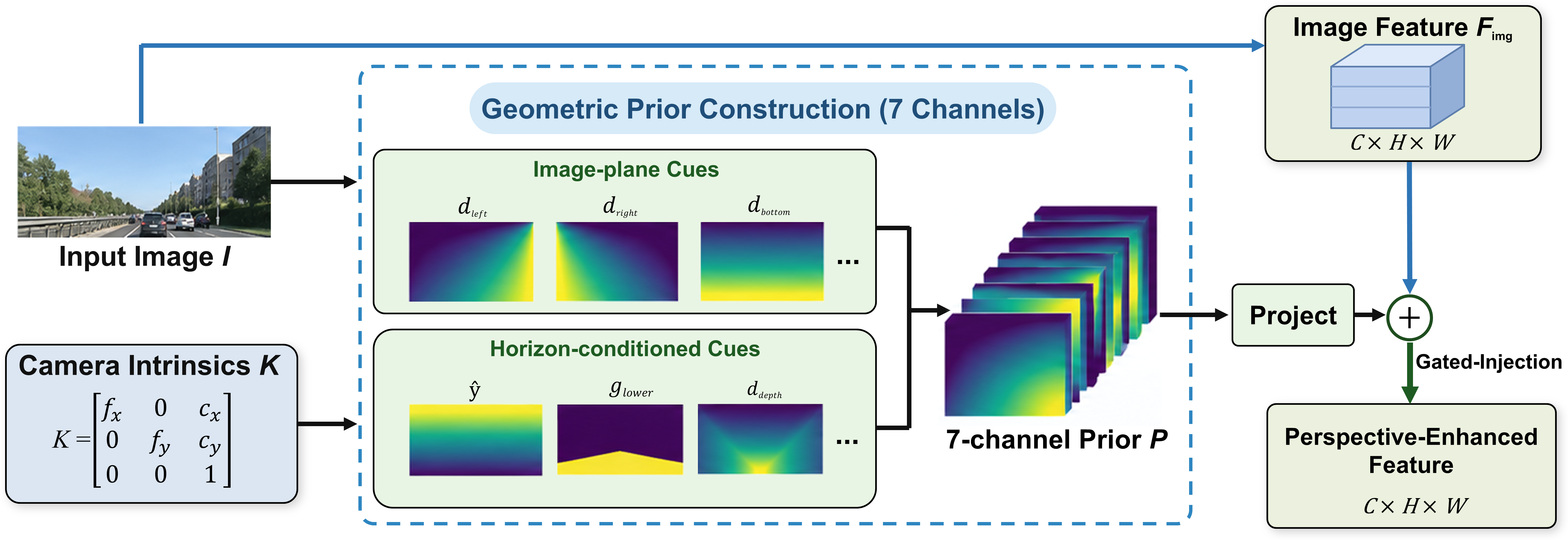}
	\caption{\textbf{Perspective-to-polar positional encoding ($P$).} Camera intrinsics and learnable horizon cues form a 7-channel geometric prior $\mathbf{P}$ fused via gated injection.}
	\label{fig:module_p}
\end{figure}

Let $\mathbf{F} \in \mathbb{R}^{B \times C \times H_f \times W_f}$ denote the front-view feature map, which is first projected into $\mathbf{F}' = \Phi(\mathbf{F})$. For each grid location $(a, b)$ ($a \in \{0, \dots, H_f-1\}$, $b \in \{0, \dots, W_f-1\}$) with normalized coordinates $\tilde{u}_b = b / (W_f - 1)$ and $\tilde{v}_a = a / (H_f - 1)$, we encode image boundary cues as $d_{\text{left}} = \tilde{u}$, $d_{\text{right}} = 1 - \tilde{u}$, $d_{\text{bottom}} = 1 - \tilde{v}$, and $y_{\text{norm}} = \tilde{v}$. To capture vertical perspective transitions without hard cropping heuristics, we introduce a learnable horizon reference $h = \sigma(\eta) \in (0, 1)$ initialized near the road-to-sky transition, where $\sigma(\cdot)$ is the sigmoid function, and compute a soft road-region weight:
\begin{equation}
	g(\tilde{u}, \tilde{v}) = \sigma\!\left(\frac{\tilde{v} - h}{\tau}\right),
\end{equation}
with temperature $\tau$. Horizontal viewing azimuths are derived from scaled camera intrinsics $f_x' = s_x f_x$ and $c_x' = s_x c_x$ ($s_x = W / W_0$ for original width $W_0$ and input width $W$). For pixel column $u_{\text{px}} \in [0, W-1]$, the normalized viewing angle is:
\begin{equation}
	\begin{aligned}
		\theta_{\text{img}}(u_{\text{px}}) &= \arctan\!\left(\frac{u_{\text{px}} - c_x'}{f_x'}\right), \\
		\tilde{\theta}_{\text{img}} &= \operatorname{clip}\!\left(\frac{\theta_{\text{img}}}{\theta_{\max}}, -1, 1\right),
	\end{aligned}
\end{equation}
linking image columns to polar BEV directions. In addition, the vertical offset below $h$, $\Delta \tilde{v} = \max(\tilde{v} - h, 0)$, provides a coarse relative depth cue:
\begin{equation}
	d_{\text{depth}} = \frac{\log\big(1 + (\Delta \tilde{v} + \epsilon)^{-1}\big)}{\log(1 + \epsilon^{-1})} \cdot g(\tilde{u}, \tilde{v}),
\end{equation}
where $\epsilon$ ensures numerical stability. As detailed in Fig.~\ref{fig:module_p}, we stack seven cues into $\mathbf{P}$ --- the three image-plane distances $d_{\text{left}}, d_{\text{right}}, d_{\text{bottom}}$, the horizon-normalized height $\hat{y}$, the lower-boundary cue $g_{\text{lower}}$, the azimuth prior $\tilde{\theta}_{\text{img}}$, and the depth cue $d_{\text{depth}}$ --- and fuse them via a learnable projection $\Psi_p$ and a scalar gate $\gamma = \sigma(\alpha)$:
\begin{equation}
	\mathbf{F}_p = \mathbf{F}' + \Psi_p(\mathbf{P}) \odot \big((1 - \gamma) + \gamma\, g_{\text{lower}}\big),
\end{equation}
where $\odot$ denotes element-wise multiplication and $g_{\text{lower}}$ is the channel that carries the horizon-relative lower-boundary evidence used by the gate.
\subsection{Perspective-Density-Guided Radial Discretization}
\label{sec:radial_discretization}
\begin{figure}[t]
	\centering
	\includegraphics[width=0.96\columnwidth]{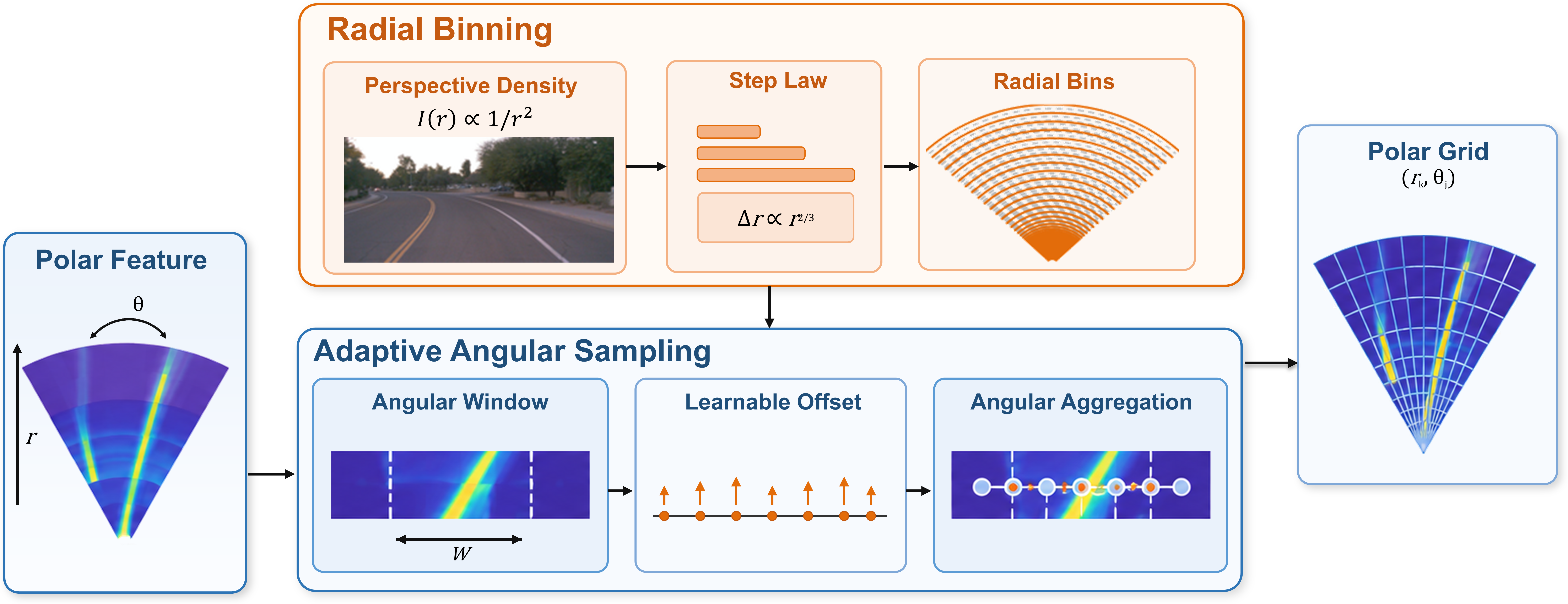}
	\caption{\textbf{Radial discretization ($R$) and adaptive angular sampling ($A$).} Top: Module $R$ partitions radial bins via perspective density ($\Delta r \propto r^{2/3}$). Bottom: Module $A$ aggregates off-radial cues using learnable angular offsets.}
	\label{fig:module_ar}
\end{figure}

Partitioning $[r_{\min}, r_{\max}]$ into $N_r$ radial bins $\mathcal{R} = \{r_k\}_{k=0}^{N_r}$ with uniform spacing ignores the severe foreshortening of distant lanes. Let $\mathcal{I}(r)$ denote the \emph{radial} sampling density, i.e., the image pixel support available per unit radial distance along a ground ray. For a pinhole camera, a ground patch of width $\mathrm{d}r$ at distance $r$ covers image area $\propto r\,\mathrm{d}r \cdot r^{-3} = \mathrm{d}r / r^{2}$, where $r^{-3}$ is the Jacobian of the ground-plane-to-image map and $r\,\mathrm{d}r$ the panel area, hence $\mathcal{I}(r) \propto 1 / r^2$. For bin centers $\bar{r}_k = (r_{k-1} + r_k)/2$, the density-weighted quantization error over a smooth spatial feature field $f(\cdot)$ is:
\begin{equation}
	J(\mathcal{R}) = \sum_{k=1}^{N_r} \int_{r_{k-1}}^{r_k} \|f(r) - f(\bar{r}_k)\|_2^2 \, \mathcal{I}(r) \, dr.
\end{equation}
Under a local Taylor expansion $f(r) - f(\bar{r}_k) \approx f'(\bar{r}_k)(r - \bar{r}_k)$, standard high-resolution companding theory~\cite{bennett} yields an optimal bin width $\Delta r \propto (\mathcal{I}(r)\|f'(r)\|_2^2)^{-1/3}$. Treating local feature variation as approximately stationary ($\|f'(r)\|_2 \approx \text{const}$) produces a geometric heuristic prior $\Delta r \propto \mathcal{I}(r)^{-1/3} \propto r^{2/3}$.
To allocate finer resolution at close range while avoiding extreme bin expansion near $r_{\max}$ during early training, we initialize radial boundaries with a smooth quadratic schedule:
\begin{equation}
	r_k^{(0)} = r_{\min} + \left(\frac{k}{N_r}\right)^2 (r_{\max} - r_{\min}), \quad k = 0, \dots, N_r,
\end{equation}
whose bin width $\Delta r_k^{(0)} = \frac{2k - 1}{N_r^2}(r_{\max} - r_{\min})$ increases monotonically with distance. To avoid per-frame boundary prediction overhead while adapting to camera mounting geometry and dataset depth statistics, we learn a dataset-level discretization parameterized by $N_r$ unconstrained logits $\{w_k\}_{k=1}^{N_r}$ initialized by inverting $\{r_k^{(0)}\}$:
\begin{equation}
	\begin{aligned}
		\Delta r_k &= (r_{\max} - r_{\min}) \frac{\operatorname{softplus}(w_k)}{\sum_{j=1}^{N_r} \operatorname{softplus}(w_j)}, \\
		r_k &= r_{\min} + \sum_{j=1}^{k} \Delta r_j,
	\end{aligned}
\end{equation}
for $k = 1, \dots, N_r$, guaranteeing strict monotonicity ($r_{k-1} < r_k$) and fixed endpoints ($r_0 = r_{\min}, r_{N_r} = r_{\max}$). Rather than imposing a rigid analytical grid, we apply the $r^{2/3}$ law as a soft information-density regularizer. Viewing the binning as a piecewise-constant approximation of the feature field, its weighted $L_2$ reconstruction error, i.e., the Bennett distortion of $\mathcal{R}$, is minimized by the geometric law $\mathcal{R}^{*}$, so we penalize the normalized excess over that optimum:
\begin{equation}
	J_{\ell_2}(\mathcal{R}) = \sum_{k=1}^{N_r} \frac{(\Delta r_k)^{3}}{\bar{r}_k^{2}}, \qquad
	\mathcal{L}_{\text{info}} = \frac{J_{\ell_2}(\mathcal{R})}{J_{\ell_2}(\mathcal{R}^{*})} - 1 \;\ge\; 0.
\end{equation}
Although $r_k^{(0)}$ initializes narrow near-field intervals ($\Delta r_1^{(0)} \approx 0.016\text{ m}$), unconstrained optimization under $\mathcal{L}_{\text{info}}$ rapidly relaxes near-range bins to $\sim 0.2\text{ m}$ while preventing far-range bin collapse (see Fig.~\ref{fig:module_ar}, top).
\paragraph{Perspective-to-Polar Feature Sampling.}
Using the learnable radial bin centers $\bar{r}_k = \frac{1}{2}(r_{k-1} + r_k)$ ($k=1,\dots,N_r$) and uniform angular bin centers $\bar{\theta}_n$ ($n=1,\dots,N_\theta$), we form a ground-plane 3D grid $\mathbf{p}_{kn}^{\text{gnd}} = (\bar{r}_k \sin\bar{\theta}_n, \bar{r}_k \cos\bar{\theta}_n, 0, 1)^\top$ in homogeneous ego coordinates and project it via ego-to-image matrix $\mathbf{T}_{\text{ego}\to\text{img}}$ to normalized image coordinates $(u_{kn}, v_{kn}) \in [-1, 1]^2$. The polar feature map $\mathbf{F}_{\text{polar}} \in \mathbb{R}^{B \times C \times N_r \times N_\theta}$ is sampled via bilinear interpolation $\mathcal{B}(\cdot)$ with out-of-view mask $M_{kn}^{\text{valid}} \in \{0, 1\}$:
\begin{equation}
	\mathbf{F}_{\text{polar}}[:, :, k, n] = M_{kn}^{\text{valid}} \cdot \mathcal{B}\big(\mathbf{F}_p, (u_{kn}, v_{kn})\big).
\end{equation}
Notably, the same learnable boundaries $\{r_k\}$ are shared across this feature sampler, the decoder's polar reference points, and $\mathcal{L}_{\text{info}}$, allowing 3D detection gradients to directly optimize spatial discretization.
\subsection{Adaptive Angular Feature Aggregation}
\label{sec:angular_aggregation}
As shown in Fig.~\ref{fig:module_ar} (bottom), because curved lanes, splits, merges, and vehicle yaw shift lane evidence across adjacent azimuths, P2Lane adaptively aggregates features along the angular axis of $\mathbf{F}_{\text{polar}}$ while preserving the full $(N_r, N_\theta)$ polar grid resolution. Given $K_s$ symmetric base angular offsets $\{b_m\}_{m=1}^{K_s}$ centered at zero, a lightweight $3 \times 3$ convolutional offset predictor takes $\mathbf{F}_{\text{polar}}$ and outputs residual shifts $\boldsymbol{\delta} \in \mathbb{R}^{B \times N_r \times N_\theta \times K_s}$. For each radial bin $k \in \{0, \dots, N_r - 1\}$ and angular index $n \in \{0, \dots, N_\theta - 1\}$, the continuous sampling locations along the angular axis are:
\begin{equation}
	s_{knm} = n + b_m + \tanh(\delta_{knm}) \frac{W_\theta}{2}, \quad m = 1, \dots, K_s,
\end{equation}
where $W_\theta$ is the angular window width in bins, i.e., the span covered by the $K_s$ offsets; it is an offset scale of the aggregation window and is unrelated to the angular range of the polar grid.
Features are sampled via 1D bilinear interpolation with boundary clamping and aggregated across the $K_s$ offsets via learnable channel projections $\{\mathbf{W}_m \in \mathbb{R}^{C \times C}\}_{m=1}^{K_s}$ to produce $\mathbf{G} \in \mathbb{R}^{B \times C \times N_r \times N_\theta}$:
\begin{equation}
	\begin{aligned}
		\mathbf{G}[:, :, k, n] &= \sum_{m=1}^{K_s} \mathbf{W}_m \sum_{q \in \{\lfloor s_{knm} \rfloor, \lceil s_{knm} \rceil\}} \omega_q(s_{knm}) \\
		&\quad \times \mathbf{F}_{\text{polar}}\big[:, :, k, \tilde{q}\big], \\
		\tilde{q} &= \operatorname{clamp}(q, 0, N_\theta - 1),
	\end{aligned}
\end{equation}
where $\omega_q(s) = 1 - |s - q|$ denotes the 1D linear interpolation weight.

\subsection{Instance-Aware Polar Lane Decoder}
\label{sec:decoder}
\begin{figure*}[t]
	\centering
	\includegraphics[width=0.95\textwidth]{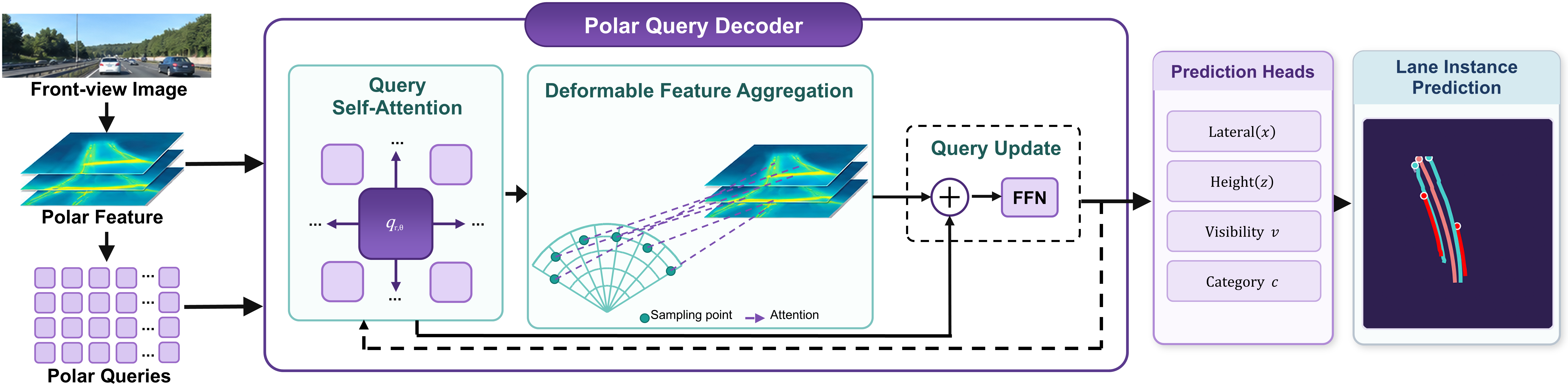}
	\caption{\textbf{Instance-aware polar query decoder ($Q$).} Polar lane queries exchange information through self-attention and aggregate features from the polar grids with deformable sampling; the updated queries are decoded into lateral offset, height, visibility and category predictions.}
	\label{fig:module_q}
\end{figure*}

As illustrated in Fig.~\ref{fig:module_q}, the decoder initializes $Q$ lane queries with uniform angular anchors $\theta_q = \theta_{\min} + \frac{q}{Q - 1}(\theta_{\max} - \theta_{\min})$ ($q = 0, \dots, Q - 1$) and polar positional embeddings built from the shared boundaries $\{r_k\}$. Across $L$ decoder layers, queries perform self-attention interaction~\cite{vaswani} and cross-attend to the aggregated polar features $\mathbf{G}$ to predict lateral offsets $\hat{x}_{ij}$, heights $\hat{z}_{ij}$, visibility logits $\hat{v}_{ij}$, and class logits $\hat{c}_i$ at the fixed longitudinal anchors $\{y_j\}_{j=1}^{M}$.
To capture holistic intra-lane correlations across visible and occluded segments, an auxiliary instance branch predicts instance masks $\mathbf{M}$ and fuses instance-level embeddings with the polar queries. Positive instance targets are constructed from valid lane IDs in the ground-truth lane index map $\mathbf{S}$:
\begin{equation}
	\hat{\mathbf{M}}_i = \mathbb{I}(\mathbf{S} = i), \quad i \in \{n \mid n > 0, \, n \in \mathbf{S}\},
\end{equation}
where $\mathbb{I}(\cdot)$ is the indicator function. Objectness prediction $s_{\text{obj}}$ is supervised with continuous mask IoU quality targets $y_{\text{obj}} = \operatorname{IoU}(\mathbf{M}, \hat{\mathbf{M}})$ via $\mathcal{L}_{\text{obj}} = \mathcal{L}_{\text{BCE}}(s_{\text{obj}}, y_{\text{obj}})$, where $\mathcal{L}_{\text{BCE}}$ is the binary cross-entropy with logits.
\subsection{Training Objective}
\label{sec:loss}
The total training objective combines sparse instance, 3D lane regression, classification, pixel-aligned ground-coordinate consistency, and density regularization losses:
\begin{equation}
	\begin{aligned}
		\mathcal{L} = {} & \lambda_s \mathcal{L}_{\text{sparse}} + \lambda_x \mathcal{L}_x + \lambda_z \mathcal{L}_z + \lambda_v \mathcal{L}_v \\
		& + \lambda_c \mathcal{L}_c + \lambda_p \mathcal{L}_{\text{proj}} + \lambda_i \mathcal{L}_{\text{info}}.
	\end{aligned}
\end{equation}
The visibility-weighted coordinate losses are:
\begin{equation}
	\begin{aligned}
		\mathcal{L}_x &= \frac{\sum_{j=1}^{M} v_{ij} |\hat{x}_{ij} - x_{ij}|}{\sum_{j=1}^{M} v_{ij} + \epsilon}, \\
		\mathcal{L}_z &= \frac{\sum_{j=1}^{M} v_{ij} |\hat{z}_{ij} - z_{ij}|}{\sum_{j=1}^{M} v_{ij} + \epsilon},
	\end{aligned}
\end{equation}
paired with binary cross-entropy visibility loss $\mathcal{L}_v$, cross-entropy category loss $\mathcal{L}_c$, and auxiliary instance loss $\mathcal{L}_{\text{sparse}} = \lambda_{\text{ce}}\mathcal{L}_{\text{ce}} + \lambda_m\mathcal{L}_{\text{mask}} + \lambda_d\mathcal{L}_{\text{dice}} + \lambda_o\mathcal{L}_{\text{obj}}$.
\paragraph{Per-layer grid transformation.}
The initial polar ground grid $\mathbf{P}_0^{\text{gnd}}$ lies on the $z = 0$ plane and therefore ignores the frame-specific camera pitch and mounting height. To absorb this residual, each decoder layer regresses a two-degree-of-freedom extrinsic correction from the concatenation of the fused FPN feature map with the four-channel image-plane projection of the current reference points, through two strided convolutions, global average pooling and two $1 \times 1$ layers that output a pitch residual $\Delta\theta_\ell$ and a height offset $\Delta z_\ell$, assembled into a homogeneous transform $\Delta\mathbf{M}_\ell \in \mathbb{SE}(3)$. We deliberately restrict the correction to these two degrees of freedom, since lateral translation and yaw are fixed by calibration and letting them vary would allow the grid to drift away from the road. The increments are accumulated as $\mathbf{M}^{(\ell)} = \operatorname{sg}(\mathbf{M}^{(\ell-1)})\,\Delta\mathbf{M}_\ell$, where $\operatorname{sg}(\cdot)$ stops the gradient from flowing through the previous estimate, and the initial grid is warped into layer-specific reference points $\mathbf{P}_{\text{gnd}}^{(\ell)} = \mathbf{P}_0^{\text{gnd}} (\mathbf{M}^{(\ell)})^\top$. The transform never acts on the query tokens themselves: it only repositions the reference points, so its effect reaches the queries through the deformable attention of the next layer. The predictor is initialized with a small gain so that $\mathbf{M}^{(0)} \approx \mathbf{I}$ and training starts from the nominal geometry.

\paragraph{Pixel-Aligned Ground-Coordinate Consistency Loss.}
Unlike pure 2D reprojection errors that are insensitive to depth drift along camera rays, $\mathcal{L}_{\text{proj}}$ acts on the \emph{sampling geometry} rather than on the regressed lane coordinates: it constrains the reference points produced by the per-layer warping above. These reference points, together with dense ground-truth lane points, are projected onto a coarse $H_c \times W_c$ image canvas and scatter-averaged in metric ego coordinates within each cell $(p, q)$ to yield $\bar{\mathbf{p}}_{p,q}^{(\ell)}$ and $\bar{\mathbf{p}}_{p,q}^{\text{gt}}$, with binary occupancy masks $V_{p,q}^{(\ell)}, V_{p,q}^{\text{gt}} \in \{0, 1\}$. Since pixel-cell alignment already constrains the lateral ray, the loss supervises longitudinal distance ($y$) and elevation ($z$) over jointly occupied cells $V_{p,q}^{\text{both}} = V_{p,q}^{\text{gt}} V_{p,q}^{(\ell)}$:
\begin{equation}
	\begin{aligned}
		\mathcal{L}_{\text{proj}} &= \frac{1}{L} \sum_{\ell=1}^{L} \frac{1}{\max\!\left(\sum_{p,q} V_{p,q}^{\text{both}}, 1\right)} \sum_{p,q} V_{p,q}^{\text{both}} \\
		&\quad \cdot \Big(\beta_y \, \ell_{\text{S1}}\big(\bar{y}_{p,q}^{(\ell)}, \bar{y}_{p,q}^{\text{gt}}\big) + \beta_z \, \ell_{\text{S1}}\big(\bar{z}_{p,q}^{(\ell)}, \bar{z}_{p,q}^{\text{gt}}\big)\Big),
	\end{aligned}
\end{equation}
where $\ell_{\text{S1}}(\cdot)$ is the Smooth-$L_1$ loss and $(\beta_y, \beta_z) = (0.1, 1.0)$, i.e., elevation is weighted ten times more than distance. When the projected reference points share few cells with the ground truth ($V_{p,q}^{\text{both}} = 0$), direct 3D coordinate supervision ($\mathcal{L}_x, \mathcal{L}_z$) drives coarse localization; once they fall into the same image cells, $\mathcal{L}_{\text{proj}}$ activates and pulls the sampling positions back onto the ground-consistent ray cells.

%% file: 4_experiments.tex
\section{Experiments}
\label{sec:experiments}
\subsection{Datasets and Evaluation Metrics}
\label{sec:datasets}
\paragraph{OpenLane.}
OpenLane~\cite{persformer} is a large-scale real-world 3D lane dataset built upon Waymo Open Dataset~\cite{waymo}, comprising 200K frames across 1,000 segments with 14 lane categories and six validation scenario subsets (\textit{Up \& Down}, \textit{Curve}, \textit{Extreme Weather}, \textit{Night}, \textit{Intersection}, and \textit{Merge \& Split}). Following the standard protocol~\cite{persformer} ($1.5\text{ m}$ matching threshold over $0\text{--}100\text{ m}$), we report F1 score, category accuracy, and near ($0\text{--}40\text{ m}$) / far ($40\text{--}100\text{ m}$) lateral ($X$) and vertical ($Z$) errors.
\paragraph{ONCE-3DLanes \& Apollo 3D Synthetic.}
ONCE-3DLanes~\cite{once3dlane} contains 211K real-world frames across diverse weather and road topologies, evaluated via F1 score, precision, recall, and unilateral Chamfer Distance (CD). Apollo 3D Synthetic~\cite{genlanenet} contains over 10.5K synthetic frames across \textit{Balanced Scene}, \textit{Rare Subset}, and \textit{Visual Variations}, evaluated via F1 score, Average Precision (AP), and near/far $X$/$Z$ errors.
\begin{table*}[t]
	\centering
	\caption{\textbf{Quantitative comparison on the OpenLane validation set.} ``Single'' and ``Multi'' denote single-frame and multi-frame temporal inputs, respectively. $\dagger$: HSDF-Lane equipped with FPN; $\ddagger$: SGC-Lane with SD-map priors. FPS for P2Lane is measured on a single RTX 5090 GPU. Best results per metric are highlighted in \textbf{bold}.}
	\label{tab:openlane_main}
	\setlength{\tabcolsep}{4.5pt}
	\resizebox{\textwidth}{!}{
		\begin{tabular}{lccccccccccc}
			\toprule
			Method & Venue & Backbone & Input & F1 (\%) $\uparrow$ & Cat Acc (\%) $\uparrow$ & X Near (m) $\downarrow$ & X Far (m) $\downarrow$ & Z Near (m) $\downarrow$ & Z Far (m) $\downarrow$ & Params (M) & FPS \\
			\midrule
			3D-LaneNet~\cite{3dlanenet} & ICCV'19 & VGG-16 & Single & 44.1 & -- & 0.479 & 0.572 & 0.367 & 0.443 & -- & 118 \\
			Gen-LaneNet~\cite{genlanenet} & ECCV'20 & ERFNet & Single & 32.3 & -- & 0.593 & 0.494 & 0.140 & 0.195 & -- & 24 \\
			PersFormer~\cite{persformer} & ECCV'22 & EffNet-B7 & Single & 50.5 & 89.5 & 0.319 & 0.325 & 0.112 & 0.141 & -- & 12 \\
			CurveFormer~\cite{curveformer} & ICRA'23 & EffNet-B7 & Single & 50.5 & -- & 0.340 & 0.772 & 0.207 & 0.651 & -- & -- \\
			CurveFormer++~\cite{curveformerpp} & T-ITS'24 & ResNet-50 & Multi & 52.5 & 87.8 & 0.333 & 0.805 & 0.186 & 0.687 & -- & -- \\
			Anchor3DLane~\cite{anchor3dlane} & CVPR'23 & ResNet-18 & Single & 53.1 & 90.0 & 0.276 & 0.311 & 0.107 & 0.138 & -- & 75 \\
			BEV-LaneDet~\cite{bevlanedet} & CVPR'23 & ResNet-34 & Single & 58.4 & -- & 0.309 & 0.659 & 0.244 & 0.631 & -- & 83 \\
			LaneCPP~\cite{lanecpp} & CVPR'24 & EffNet-B7 & Single & 60.3 & -- & 0.264 & 0.310 & 0.077 & 0.117 & -- & -- \\
			LATR~\cite{latr} & ICCV'23 & ResNet-50 & Single & 61.9 & 92.0 & 0.219 & 0.259 & 0.075 & 0.104 & -- & 14 \\
			PolarLane~\cite{polarlane} & ESWA'25 & ResNet-50 & Single & 62.2 & 91.5 & 0.217 & 0.260 & 0.071 & 0.102 & 49.5 & 27 \\
			PVALane~\cite{pvalane} & AAAI'24 & ResNet-50 & Single & 62.7 & -- & 0.232 & 0.259 & 0.092 & 0.118 & -- & -- \\
			GLane3D~\cite{glane3d} & CVPR'25 & ResNet-50 & Single & 63.9 & -- & 0.193 & 0.234 & 0.065 & 0.090 & -- & 28 \\
			SGC-Lane$^\ddagger$~\cite{sgclane} & ECCV'26 & -- & Single & 65.6 & -- & -- & -- & -- & -- & -- & -- \\
			ReManNet~\cite{remannet} & CVPR'26 & ResNet-50 & Single & 65.7 & \textbf{94.7} & 0.189 & \textbf{0.205} & \textbf{0.060} & \textbf{0.072} & -- & -- \\
			SparseLaneSTP~\cite{sparselanestp} & ICCV'25 & ResNet-50 & Multi & 66.1 & -- & 0.203 & 0.240 & 0.066 & 0.092 & -- & -- \\
			HSDF-Lane~\cite{hsdflane} & ECCV'26 & ResNet-50 & Single & 66.3 & -- & 0.201 & 0.223 & 0.088 & 0.114 & -- & -- \\
			HSDF-Lane$^\dagger$~\cite{hsdflane} & ECCV'26 & ResNet-50 & Single & 66.9 & -- & \textbf{0.186} & 0.226 & 0.084 & 0.114 & -- & -- \\
			\midrule
			\textbf{P2Lane (Ours)} & -- & ResNet-50 & Single & \textbf{67.22} & 92.64 & 0.213 & 0.243 & 0.078 & 0.108 & 52.18 & 42.7 \\
			\bottomrule
		\end{tabular}
	}
\end{table*}
\begin{table*}[t]
	\centering
	\caption{\textbf{Per-scene F1 score (\%) comparison on the OpenLane validation set.} P2Lane achieves substantial gains on geometrically complex road topologies such as \textit{Curve} and \textit{Merge \& Split}.}
	\label{tab:openlane_scene}
	\setlength{\tabcolsep}{7pt}
	\resizebox{\textwidth}{!}{
		\begin{tabular}{lccccccc}
			\toprule
			Method & All & Up \& Down & Curve & Extreme Weather & Night & Intersection & Merge \& Split \\
			\midrule
			3D-LaneNet~\cite{3dlanenet} & 44.1 & 40.8 & 46.5 & 47.5 & 41.5 & 32.1 & 41.7 \\
			PersFormer~\cite{persformer} & 50.5 & 42.4 & 55.6 & 48.6 & 46.6 & 40.0 & 50.7 \\
			CurveFormer~\cite{curveformer} & 50.5 & 45.2 & 56.6 & 49.7 & 49.1 & 42.9 & 45.4 \\
			Anchor3DLane~\cite{anchor3dlane} & 53.1 & 45.5 & 56.2 & 51.9 & 47.2 & 44.2 & 50.5 \\
			BEV-LaneDet~\cite{bevlanedet} & 58.4 & 48.7 & 63.1 & 53.4 & 53.4 & 50.3 & 53.7 \\
			LaneCPP~\cite{lanecpp} & 60.3 & 53.6 & 64.4 & 56.7 & 54.9 & 52.0 & 58.7 \\
			LATR~\cite{latr} & 61.9 & 55.2 & 68.2 & 57.1 & 55.4 & 52.3 & 61.5 \\
			PolarLane~\cite{polarlane} & 62.2 & 53.4 & 68.0 & 57.9 & 55.1 & 53.1 & 61.4 \\
			PVALane~\cite{pvalane} & 62.7 & 54.1 & 67.3 & 62.0 & 57.2 & 53.4 & 60.0 \\
			ReManNet~\cite{remannet} & 65.7 & \textbf{63.2} & 67.9 & \textbf{68.6} & \textbf{65.3} & \textbf{60.2} & 59.9 \\
			\midrule
			\textbf{P2Lane (Ours)} & \textbf{67.22} & 59.74 & \textbf{74.40} & 59.63 & 59.15 & 59.65 & \textbf{67.48} \\
			\midrule
			$\Delta$ vs PolarLane & +5.02 & +6.34 & +6.40 & +1.73 & +4.05 & +6.55 & +6.08 \\
			\bottomrule
		\end{tabular}
	}
\end{table*}
\subsection{Implementation Details}
\label{sec:impl_details}
We adopt ResNet-50~\cite{resnet} with FPN~\cite{fpn} as the visual backbone and resize the $1920 \times 1280$ inputs to $960 \times 720$. The polar BEV grid partitions $[3, 103]\text{ m}$ into $N_r = 80$ learnable radial bins and $[-45^\circ, 45^\circ]$ into $N_\theta = 120$ uniform angular bins, with $K_s = 7$ sampling offsets per radial bin. The learnable horizon $\eta$ is initialized to $h = \sigma(\eta) = 0.5$ with $\tau = 0.05$. The decoder uses $L = 6$ layers and $Q = 64$ queries, each regressed at $40$ fixed longitudinal anchors sampled uniformly over $[3, 103]$~m and matched via Hungarian assignment, with $H_c \times W_c = 20 \times 30$, $(\beta_y, \beta_z) = (0.1, 1.0)$, and loss weights $(\lambda_x, \lambda_z, \lambda_v, \lambda_c, \lambda_p, \lambda_i) = (1.0, 1.0, 1.0, 0.5, 0.1, 0.1)$, the auxiliary instance term weighted by $\lambda_s = 10$ with relative weights $(\lambda_{\text{ce}}, \lambda_m, \lambda_d, \lambda_o) = (2.0, 5.0, 2.0, 1.0)$ applied before this outer factor, the angular normalizer $\theta_{\max} = 45^\circ$, and an aggregation window of $W_\theta = 15$ bins. Under the standard single-frame setting, all models are trained with AdamW~\cite{adamw} (initial lr $1 \times 10^{-4}$, weight decay $0.01$, cosine schedule~\cite{sgdr} with $300$-step warm-up, gradient clipping at $50$) for $32$ epochs at batch size $32$ on OpenLane and ONCE-3DLanes ($100$ epochs on Apollo 3D Synthetic), using $0.1\times$ learning rates for sampling offsets and bin-width logits plus stochastic weight averaging over the second half of training. Inference speed (FPS) is measured on a single NVIDIA RTX 5090 GPU with batch size $1$.
\subsection{Comparison with State-of-the-Art Methods}
\label{sec:sota}
\paragraph{Results on OpenLane.}
As shown in Table~\ref{tab:openlane_main}, P2Lane achieves the highest overall F1 score of \textbf{67.22\%} ($69.63\%$ precision, $64.97\%$ recall) and $92.64\%$ category accuracy, outperforming PolarLane~\cite{polarlane} ($62.2\%$) by \textbf{5.02} points, GLane3D~\cite{glane3d} ($63.9\%$) by \textbf{3.32} points, ReManNet~\cite{remannet} ($65.7\%$) by \textbf{1.52} points, and the FPN-equipped HSDF-Lane~\cite{hsdflane} ($66.9\%$) by \textbf{0.32} points. It also surpasses the temporal detector SparseLaneSTP~\cite{sparselanestp} ($66.1\%$) and the map-guided SGC-Lane~\cite{sgclane} ($65.6\%$). Compared with PolarLane, P2Lane lowers lateral errors across both near ($0.213\text{ m}$) and far ($0.243\text{ m}$) ranges, showing minimal degradation in the $40\text{--}100\text{ m}$ far zone. P2Lane runs at \textbf{42.7 FPS} with \textbf{52.18M} parameters.
In per-scene evaluations (Table~\ref{tab:openlane_scene}), P2Lane establishes large margins on geometrically complex topologies, reaching \textbf{74.40\%} F1 on \textit{Curve} (+6.50 and +6.20 points over ReManNet and LATR) and \textbf{67.48\%} F1 on \textit{Merge \& Split} (+7.58 and +5.98 points over ReManNet and LATR), confirming that deformable angular aggregation tracks off-radial and bifurcating structures across adjacent azimuths. On \textit{Up \& Down} slopes, P2Lane attains \textbf{59.74\%} F1 (+6.34 points over PolarLane), showing that iterative query refinement and $\mathcal{L}_{\text{proj}}$ effectively compensate for initial planar sampling priors.
\paragraph{Results on ONCE-3DLanes and Apollo 3D Synthetic.}
On ONCE-3DLanes (Table~\ref{tab:once}), P2Lane achieves \textbf{83.13\%} F1 (+2.37 points over PolarLane) and reduces Chamfer Distance by 26.5\% to \textbf{0.036\,m}. On Apollo 3D Synthetic, P2Lane reaches \textbf{97.6\%} / \textbf{98.2\%} / \textbf{97.5\%} F1 on \textit{Balanced Scene}, \textit{Rare Subset}, and \textit{Visual Variations}, consistently outperforming PolarLane ($96.9\%$, $96.7\%$, and $95.5\%$).
\begin{table}[H]
	\centering
	\caption{\textbf{Quantitative comparison on the ONCE-3DLanes} validation set.}
	\label{tab:once}
	\setlength{\tabcolsep}{5pt}
	\resizebox{\columnwidth}{!}{
		\begin{tabular}{lcccc}
			\toprule
			Method & F1 (\%) $\uparrow$ & Prec. (\%) $\uparrow$ & Rec. (\%) $\uparrow$ & CD (m) $\downarrow$ \\
			\midrule
			3D-LaneNet~\cite{3dlanenet} & 44.73 & 61.46 & 35.16 & 0.127 \\
			Gen-LaneNet~\cite{genlanenet} & 45.59 & 63.95 & 35.42 & 0.121 \\
			PersFormer~\cite{persformer} & 74.33 & 80.30 & 69.18 & 0.074 \\
			Anchor3DLane~\cite{anchor3dlane} & 74.87 & 80.85 & 69.71 & 0.060 \\
			PVALane~\cite{pvalane} & 76.35 & 70.83 & \textbf{82.81} & 0.059 \\
			LATR~\cite{latr} & 80.59 & 86.12 & 75.73 & 0.052 \\
			PolarLane~\cite{polarlane} & 80.76 & 86.28 & 75.91 & 0.049 \\
			\midrule
			\textbf{P2Lane (Ours)} & \textbf{83.13} & \textbf{87.93} & 78.83 & \textbf{0.036} \\
			\bottomrule
		\end{tabular}
	}
\end{table}
\subsection{Ablation Studies}
\label{sec:ablation}
\paragraph{Effect of Core Components.}
Table~\ref{tab:ablation_modules} isolates each component starting from a stripped polar baseline ($61.62\%$ F1). The positional encoding ($P$) and the density-guided discretization ($R$) contribute $+1.27\%$ and $+1.45\%$ overall F1 respectively, the latter with a $+3.55\%$ gain on \textit{Curve}; adaptive angular aggregation ($A$) produces the largest single jump ($+1.84\%$, $66.18\%$). Query refinement ($Q$) contributes a further $+0.33\%$ overall and $+0.05\%$ on \textit{Curve} ($66.51\%$, $72.12\%$), mainly by completing instances that are fragmented by occlusion. The pixel-aligned projection loss then supplies the geometric anchoring of the sampling grid, raising \textit{Curve} F1 to \textbf{74.40\%} ($+2.28\%$) and overall F1 to \textbf{67.22\%} ($+$0.71\%), i.e., $+5.60\%$ over the baseline.
\begin{table}[H]
	\centering
	\caption{\textbf{Ablation study of core components} on the OpenLane validation set. $P$: perspective-to-polar positional encoding; $R$: density-guided adaptive radial discretization; $A$: adaptive angular aggregation; $Q$: instance-aware query refinement; $\mathcal{L}_{\text{proj}}$: pixel-aligned ground-coordinate consistency loss.}
	\label{tab:ablation_modules}
	\setlength{\tabcolsep}{3.4pt}
	\resizebox{\columnwidth}{!}{
		\begin{tabular}{lccccccc}
			\toprule
			Variant & $P$ & $R$ & $A$ & $Q$ & $\mathcal{L}_{\text{proj}}$ & F1 (\%) $\uparrow$ & Curve F1 (\%) $\uparrow$ \\
			\midrule
			Baseline & - & - & - & - & - & 61.62 & 65.45 \\
			$+ P$ & \checkmark & - & - & - & - & 62.89 & 67.21 \\
			$+ P + R$ & \checkmark & \checkmark & - & - & - & 64.34 & 70.76 \\
			$+ P + R + A$ & \checkmark & \checkmark & \checkmark & - & - & 66.18 & 72.07 \\
			$+ P + R + A + Q$ & \checkmark & \checkmark & \checkmark & \checkmark & - & 66.51 & 72.12 \\
			\textbf{Full (P2Lane)} & \checkmark & \checkmark & \checkmark & \checkmark & \checkmark & \textbf{67.22} & \textbf{74.40} \\
			\bottomrule
		\end{tabular}
	}
\end{table}
\paragraph{Radial Discretization Strategies.}
Table~\ref{tab:ablation_radial} compares five radial partitioning schemes. \textit{Uniform} spacing performs worst overall ($63.43\%$ F1) and incurs the largest near-field error ($0.215\text{ m}$), since equal radial intervals under-sample the information-dense near range. \textit{Log-polar} achieves the lowest far-range lateral error ($0.238\text{ m}$) but degrades near-field resolution, reaching $64.49\%$ F1, while \textit{Fixed Density} offers a balanced prior ($65.21\%$ F1) yet remains data-agnostic. Unregularized learnable boundaries (\textit{Adaptive w/o $\mathcal{L}_{\text{info}}$}) already reach $66.58\%$ F1, but their bin widths drift away from the density prior and yield lower far-range height accuracy ($0.110\text{ m}$). Enforcing $\mathcal{L}_{\text{info}}$ lifts F1 to \textbf{67.22\%} (+3.79\% over Uniform) and improves far-range $Z$ error to $0.108\text{ m}$, with only marginal changes to lateral errors.
\begin{table}[H]
	\centering
	\caption{\textbf{Comparison of radial discretization strategies} on the OpenLane validation set. Best results per column are in \textbf{bold}.}
	\label{tab:ablation_radial}
	\setlength{\tabcolsep}{3.2pt}
	\resizebox{\columnwidth}{!}{
		\begin{tabular}{lcc ccccc}
			\toprule
			Strategy & Learn. & $\mathcal{L}_{\text{info}}$ & F1 (\%) $\uparrow$ & X Near $\downarrow$ & X Far $\downarrow$ & Z Near $\downarrow$ & Z Far $\downarrow$ \\
			\midrule
			Uniform & - & - & 63.43 & 0.215 & 0.265 & 0.096 & 0.113 \\
			Log-polar & - & - & 64.49 & 0.211 & \textbf{0.238} & 0.080 & \textbf{0.104} \\
			Fixed Density & - & - & 65.21 & 0.210 & 0.245 & 0.078 & 0.108 \\
			Adaptive w/o $\mathcal{L}_{\text{info}}$ & \checkmark & - & 66.58 & \textbf{0.208} & 0.242 & \textbf{0.077} & 0.110 \\
			\textbf{Adaptive (Ours)} & \checkmark & \checkmark & \textbf{67.22} & 0.213 & 0.243 & 0.078 & 0.108 \\
			\bottomrule
		\end{tabular}
	}
\end{table}
\subsection{Qualitative and Interpretability Analysis}
\label{sec:qualitative}
\begin{figure}[t]
	\centering
	\includegraphics[width=0.95\columnwidth]{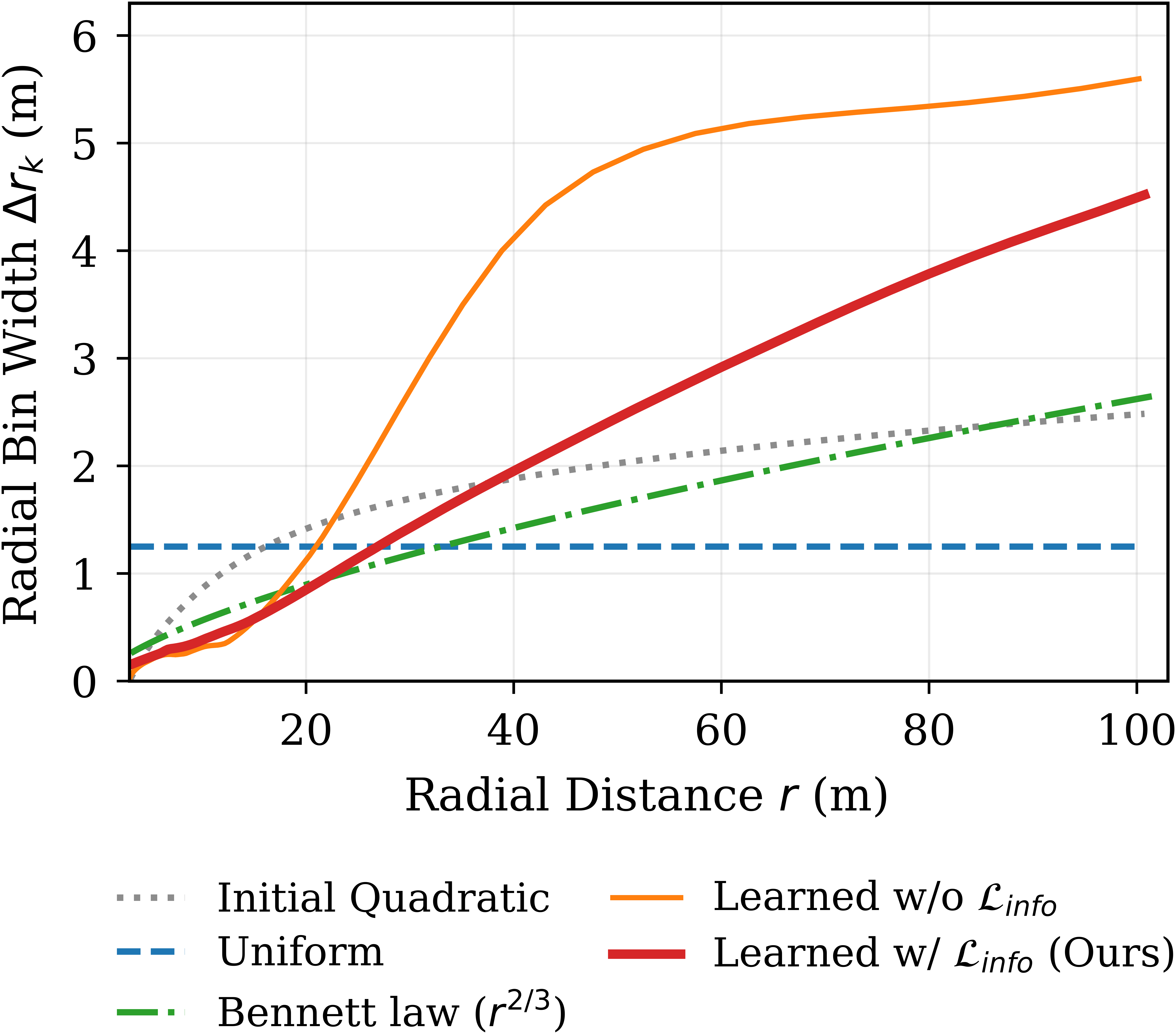}
	\caption{\textbf{Learned radial bin width distribution} across $[3, 103]\text{ m}$. Without $\mathcal{L}_{\text{info}}$, boundaries over-concentrate in the near field ($r < 20\text{ m}$) and expand abruptly beyond $5\text{ m}$ at far distances; under $\mathcal{L}_{\text{info}}$, P2Lane maintains a smooth, balanced progression.}
	\label{fig:bin_dist}
\end{figure}
\begin{figure}[t]
	\centering
	\includegraphics[width=0.96\columnwidth]{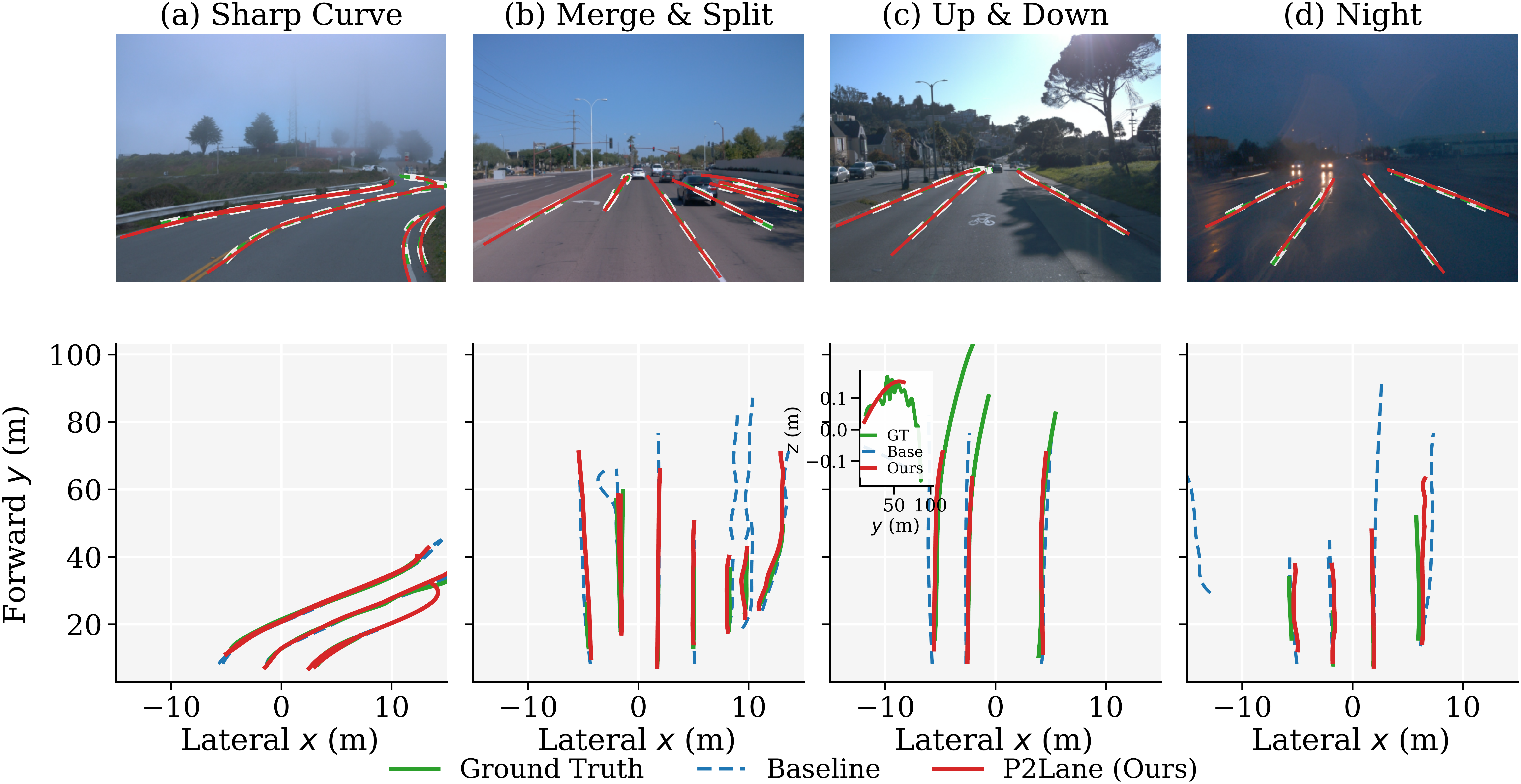}
	\caption{\textbf{Qualitative comparisons on challenging OpenLane scenarios.} Top: front-view reprojections of Ground Truth (green dashed) and P2Lane (red solid). Bottom: 3D BEV comparisons against the static polar baseline (blue dashed), with an inset $Y\text{--}Z$ elevation profile in (c).}
	\label{fig:qualitative}
\end{figure}
Fig.~\ref{fig:bin_dist} visualizes the learned radial bin widths $\{\Delta r_k\}_{k=1}^{80}$ across $[3, 103]\text{ m}$. Without $\mathcal{L}_{\text{info}}$, unconstrained optimization crowds excessive bins into $r < 20\text{ m}$ ($\Delta r_k < 0.5\text{ m}$) while stretching far-range intervals beyond $5.0\text{ m}$. With $\mathcal{L}_{\text{info}}$, the learned distribution follows a smooth perspective-aware progression adapted to OpenLane's depth statistics. Fig.~\ref{fig:qualitative} shows qualitative predictions on four challenging scenarios, where P2Lane eliminates false-positive branches and recovers sharp curves, bifurcations, steep slopes, and low-light lanes.

%% file: 5_conclusion.tex
\section{Conclusion}
\label{sec:conclusion}

We presented P2Lane, a perspective-aware adaptive polar-coordinate framework for monocular 3D lane detection. By coupling intrinsic-aware perspective-to-polar positional encoding with inverse-square density-guided radial discretization, P2Lane aligns polar spatial resolution with distance-dependent visual evidence via end-to-end learnable radial boundaries. Combined with adaptive angular aggregation, instance-aware polar queries, and pixel-aligned ground-coordinate consistency supervision, P2Lane effectively models complex 3D lane topologies without multi-frame temporal fusion, achieving \textbf{67.22\%} F1 on OpenLane and strong results on ONCE-3DLanes and Apollo 3D Synthetic at 42.7 FPS.

A natural next step is to relax the single ground plane used for polar sampling: although the per-layer transform absorbs global pitch and height residuals, the grid itself remains planar, so on steep or undulating roads it falls below the true road surface and recall suffers. Extending the construction to multiple height hypotheses or to a non-planar surface model would address this directly and further improve geometric accuracy on such terrain. Detailed analyses of the projection loss, of the perspective density model, and of the performance under strict matching thresholds are provided in the supplementary material.

%% file: 6_llm_usage.tex
\section*{LLM Usage Statement}
\label{sec:llm_usage}

During the preparation of this work, we used OpenAI (ChatGPT), DeepSeek, and Gemini to gather reviewer-style feedback on the manuscript. Specifically, these tools assisted with text editing, reviewing related work and citations, and experimental design and analysis, and were used to generate implementation code and visual figures. No AI tools were used for dataset creation or annotation, nor for developing core research ideas, hypotheses, or scientific conclusions. All tool-assisted outputs were thoroughly verified by the authors.

%% file: X_suppl.tex
\section{Sparse Reference-Grid Anchoring Regularization}
\label{sec:suppl_coverage}

The pixel-aligned ground-coordinate consistency loss $\mathcal{L}_{\text{proj}}$ is applied only to image cells that contain both projected ground-truth lane points and projected reference points. Its supervision is therefore sparse: at the locations supported by the lane annotations, it constrains the reference points of each decoder layer after the warp. This section examines how many cells take part and what residuals are computed inside them.

\paragraph{Protocol.} We use $1{,}000$ frames of the OpenLane validation set. Dense ground-truth lane points and the 3D reference points of every decoder layer are projected onto the same $H_c \times W_c = 20 \times 30$ canvas used in training. From the binary occupancy masks $V^{\text{gt}}$ and $V^{(\ell)}$ we form the intersection $V^{\text{both}}$. Layer~0 is the initial, unwarped grid; Table~\ref{tab:suppl_coverage} reports the warped layers $\ell = 1, \dots, 5$. We measure occupied and overlapping cells per frame, coverage of the ground-truth cells, canvas fill, the frequency of empty intersections, and the absolute coordinate residuals inside overlapping cells.

\begin{table}[H]
	\centering
	\caption{\textbf{Statistics of $\mathcal{L}_{\text{proj}}$} over 1{,}000 OpenLane validation frames ($20 \times 30$ canvas). GT cells and both cells are per-frame averages; GT coverage is the per-frame ratio of both cells to GT cells, averaged over frames, computed separately at each decoder layer.}
	\label{tab:suppl_coverage}
	\setlength{\tabcolsep}{4pt}
	\small
	\begin{tabular}{@{}lc@{}}
		\toprule
		Quantity & Value \\
		\midrule
		Validation frames & 1{,}000 \\
		GT cells per frame & 31.9 ($5.3\%$ of $600$) \\
		Both cells per frame & 14.6 ($2.46\%$ of $600$) \\
		GT coverage, layer 1 $\to$ layer 5 & $41.9\% \to 41.5\%$ \\
		Frames with zero overlap & $12.0\%$ \\
		Residual at layer 5, $\lvert \Delta y \rvert$ & $10.82$~m \\
		Residual at layer 5, $\lvert \Delta z \rvert$ & $0.165$~m \\
		Share of weighted $\mathcal{L}_{\text{proj}}$ from $y$ & $87\%$ \\
		\bottomrule
	\end{tabular}
\end{table}

\paragraph{Cell participation and residuals.} Ground-truth lanes occupy $31.9$ cells per frame, i.e.\ $5.3\%$ of the canvas. Of these, $14.6$ cells on average also contain projected reference points, which is $2.46\%$ of all canvas cells. Mean frame-wise coverage is close across decoder layers ($41.9\%$ at layer~1 and $41.5\%$ at layer~5). In $12.0\%$ of the frames the two sets share no cell, and those frames enter the average as zero coverage. Computing the ratio from aggregate counts instead gives approximately $46\%$; the per-frame mean is lower because every frame carries the same weight.

A matched cell can cover a long interval along the road. Ground-truth lanes are represented by dense anchors, whereas the reference points form a $64 \times 40$ lattice ($64$ queries with $40$ longitudinal anchors), separate from the $80 \times 120$ polar feature map. Averaging these sets inside one coarse image cell leaves a large difference between their mean longitudinal coordinates even when the projected locations agree. At layer~5 the mean absolute residual is $10.82$~m in $y$ and $0.165$~m in $z$; the longitudinal component accounts for $87\%$ of the weighted loss despite its smaller coefficient. The lateral coordinate enters through the shared cell occupancy, which aligns the grid laterally at cell resolution. These measurements identify $\mathcal{L}_{\text{proj}}$ as a coarse anchoring term. In the ablation, removing it lowers F1 from $67.22\%$ to $66.51\%$ and \textit{Curve} F1 from $74.40\%$ to $72.12\%$. The gain comes from coarse cell-level anchoring, which keeps the warped reference grid on the road during early training and stabilizes lateral ray alignment on curved trajectories, while fine-grained 3D coordinate regression is left to the decoder heads.

\paragraph{Canvas resolution.} We projected the same straight ground line with the dataset's \texttt{lidar2img} transform and measured the longitudinal interval covered by each hit cell. At $20 \times 30$ the span averages $9.60$~m (median $2.68$~m; $0.38$~m in the near field and $37.4$~m in the far field, with only $10$ of the $20$ rows hit). At $40 \times 60$ the mean falls to $5.04$~m and the median to $1.18$~m, while the far-field span moves from $37.4$~m to $35.7$~m; the far-field span follows the vertical resolution of the perspective projection, which degrades with range at any grid density. A finer canvas also places fewer points in each cell: the within-cell variance of the scatter average drops, deflating the raw loss by $39\%$ at $40 \times 60$ and by $67\%$ at $60 \times 90$ with no change in geometric accuracy, which would dilute the effective weight of the term at a fixed coefficient. We therefore keep $H_c \times W_c = 20 \times 30$, which preserves broad cell overlap for anchoring the sampling grid, and leave fine-grained depth regression to the decoder heads.

\section{Empirical Validation of the Perspective Density Model}
\label{sec:suppl_density}

Section~3.3 of the main paper assumes the radial density $\mathcal{I}(r) \propto r^{-2}$. We check this approximation for the deployed camera geometry by projecting cells of the polar grid with the real \texttt{lidar2img} matrix, measuring the image-plane area associated with each cell, and fitting its dependence on radial distance.

\begin{table}[H]
	\centering
	\caption{\textbf{Candidate density models and their Bennett cost} evaluated against the measured image-area statistics of the deployed grid. The exponent $\alpha$ of each law is listed next to it; $J$ is the Bennett quantization cost under the measured density, normalized as $J/J^{*}-1$ with $J^{*}$ the cost of the $r^{-2}$ model.}
	\label{tab:suppl_density}
	\setlength{\tabcolsep}{6pt}
	\resizebox{\columnwidth}{!}{
		\begin{tabular}{lccc}
			\toprule
			Density model $\mathcal{I}(r)$ & Bin law $\Delta r \propto r^{\alpha}$ & Exponent $\alpha$ & $J/J^{*}-1$ \\
			\midrule
			$\propto r^{-1}$ & $r^{1/3}$ & $+0.333$ & $+0.2036$ \\
			$\propto r^{-2}$ (ours) & $r^{2/3}$ & $+0.667$ & $0.0000$ \\
			$\propto r^{-3}$ & $r^{1}$ & $+1.000$ & $+0.4401$ \\
			\bottomrule
		\end{tabular}
	}
\end{table}

The measured density exponent is $-1.995$ against a theoretical $-2$, and the measured image-area exponent is $-1.328$ against the theoretical $-2 + 2/3 = -4/3 = -1.333$; the two agree to within $0.005$. Re-evaluating the Bennett cost under the measured density, the $r^{-2}$ model attains the lowest cost, while $r^{-1}$ is $20.4\%$ and $r^{-3}$ is $44.0\%$ more expensive. The $r^{2/3}$ binning law used in P2Lane is therefore a consistent heuristic, and the measured density is the density induced by the camera of the target dataset.

Table~\ref{tab:supp_grid_swap} reports the same substitution at inference time with fixed weights: the learned boundaries reach $67.22$ F1 against $66.83$ ($r^{1}$), $62.94$ ($r^{2/3}$), $53.99$ ($r^{1/3}$) and $48.06$ (uniform). These zero-shot figures reflect proximity to the converged boundary distribution; models trained from scratch with each law are compared in Table~5.

We also optimize the finite-bin Bennett objective numerically. With eight starting points and $N_r = 80$ boundaries, the best numerical solution differs from the closed-form $r^{2/3}$ schedule by $0.00001\%$ in objective value, with a maximum boundary displacement of $5.7$~mm, so the analytical schedule and the numerical optimum coincide at the resolution used in P2Lane.

The learned boundaries can be evaluated against the same functional,

\[
	J_{\ell_2}(\{r_k\}) = \sum_{k=1}^{N_r} \frac{(\Delta r_k)^{3}}{\bar{r}_k^{2}}, \qquad \mathcal{I}(r) = r^{-2},
\]

which is the weighted reconstruction error of the piecewise-constant radial discretization, reported in meters. Its normalized excess over the analytical boundaries $\mathcal{R}^{*}$ defines the regularizer $\mathcal{L}_{\text{info}} = J_{\ell_2}(\mathcal{R})/J_{\ell_2}(\mathcal{R}^{*}) - 1 \ge 0$.

Starting from the smooth quadratic initialization in Eq.~(7) of the main paper, the $N_r = 80$ radial boundaries are optimized end-to-end alongside the detector under the soft regularizer $\mathcal{L}_{\text{info}}$, whose target law $\mathcal{R}^{*}$ is $\Delta r \propto r^{2/3}$. Without $\mathcal{L}_{\text{info}}$ the Bennett distortion reaches $J_{\ell_2} = 2.897$~m and the far-range elevation accuracy degrades (Table~5); with $\mathcal{L}_{\text{info}}$ ($\lambda_i = 0.1$) the distortion drops by $58.5\%$ to $1.202$~m. The regularizer therefore acts as a soft drift-limiting anchor that keeps the learned boundaries near the geometric prior while leaving room for task-driven redistribution of resolution.

\section{Same-Source Baseline Comparison and Range-Stratified Evaluation}
\label{sec:suppl_strict_th}

We distinguish the published PolarLane results from the baseline reproduced in our codebase. The former are the original authors' reported numbers (Table~1: F1 $62.2\%$, near/far $Z$ errors $0.071/0.102$~m), obtained with their own software and hardware. Since the original implementation is unavailable, we implemented a fixed polar-grid baseline and trained and evaluated it alongside P2Lane with the official OpenLane evaluator on the same RTX~5090; we refer to it as \emph{Polar Baseline (Re-impl.)} in all controlled comparisons below.

The default decoding confidence threshold is $0.30$ for the re-implemented baseline and $0.25$ for P2Lane. At $0.30$ P2Lane reaches $67.20\%$ F1, a $5.04$-point difference from the baseline. The published $Z$ errors belong to the original authors' stack; in the same-source evaluation the near/far $Z$ errors are $0.078/0.108$~m for P2Lane and $0.080/0.110$~m for the re-implemented baseline.

\begin{table}[t]
	\centering
	\caption{\textbf{Range-stratified lane-level evaluation} on the full OpenLane validation set ($39{,}981$ frames, official $1.5$~m tolerance). F1, precision and recall are lane-level and computed per depth interval; $X$/$Z$ are the official near ($0$--$40$~m) and far ($40$--$100$~m) localization errors. Re-impl.\ is the fixed polar-grid baseline re-trained and re-evaluated in the same code base on the same RTX~5090.}
	\label{tab:supp_range_full}
	\scriptsize
	\setlength{\tabcolsep}{2pt}
	\begin{tabular}{llccccc}
		\toprule
		Range (m) & Method & F1 (\%) $\uparrow$ & $P$ (\%) & $R$ (\%) & $X$ (m) $\downarrow$ & $Z$ (m) $\downarrow$ \\
		\midrule
		\multicolumn{7}{l}{\textit{Lane-level detection per depth interval}} \\
		\midrule
		$0$--$20$ & P2Lane & \textbf{74.64} & \textbf{76.07} & 73.27 & \textbf{0.158} & \textbf{0.057} \\
		 & Re-impl. & 64.53 & 57.62 & \textbf{73.32} & 0.175 & 0.059 \\
		\midrule
		$20$--$40$ & P2Lane & \textbf{72.08} & \textbf{73.85} & 70.38 & \textbf{0.212} & \textbf{0.084} \\
		 & Re-impl. & 68.25 & 65.16 & \textbf{71.65} & 0.228 & 0.087 \\
		\midrule
		$40$--$60$ & P2Lane & \textbf{71.04} & \textbf{73.72} & 68.56 & \textbf{0.221} & \textbf{0.102} \\
		 & Re-impl. & 69.93 & 70.64 & \textbf{69.23} & 0.237 & 0.103 \\
		\midrule
		$60$--$80$ & P2Lane & \textbf{68.58} & \textbf{75.43} & 62.87 & \textbf{0.260} & 0.118 \\
		 & Re-impl. & 65.70 & 66.45 & \textbf{64.97} & 0.273 & \textbf{0.117} \\
		\midrule
		$80$--$100$ & P2Lane & \textbf{69.35} & \textbf{91.22} & 55.93 & 0.309 & 0.126 \\
		 & Re-impl. & 67.18 & 75.25 & \textbf{60.67} & \textbf{0.293} & \textbf{0.121} \\
		\midrule
		\multicolumn{7}{l}{\textit{Overall detection ($0$--$100$~m)}} \\
		\midrule
		All & P2Lane & \textbf{67.22} & \textbf{69.63} & 64.97 & --- & --- \\
		 & Re-impl. & 62.16 & 59.08 & \textbf{65.58} & --- & --- \\
		\midrule
		\multicolumn{7}{l}{\textit{Official localization (all matched lanes)}} \\
		\midrule
		Near & P2Lane & --- & --- & --- & \textbf{0.213} & \textbf{0.078} \\
		 & Re-impl. & --- & --- & --- & 0.228 & 0.080 \\
		Far & P2Lane & --- & --- & --- & \textbf{0.243} & \textbf{0.108} \\
		 & Re-impl. & --- & --- & --- & 0.262 & 0.110 \\
		\bottomrule
	\end{tabular}
\end{table}

P2Lane has a higher lane-level F1 in each of the five distance intervals (Table~\ref{tab:supp_range_full}). The largest difference is at $0$--$20$~m ($+10.11$ points), followed by $+3.83$ points at $20$--$40$~m and $+1.11$ points at $40$--$60$~m; across these intervals precision accounts for most of the gain while recall changes little. At longer distances precision remains higher by $8.98$ points at $60$--$80$~m and $15.97$ points at $80$--$100$~m, while recall is lower by $2.10$ and $4.74$ points, so the F1 gains there are $+2.88$ and $+2.17$ points.

The localization entries of Table~\ref{tab:supp_range_full} average over each model's matched predictions, which need not be the same lanes. Table~\ref{tab:supp_bothtp} restricts the comparison to ground-truth lanes matched by both models at the same tolerance (both-TP): on that common set the mean absolute $Z$ error of P2Lane is lower by $1.8$~mm at $1.5$~m and by $1.2$~mm at $0.5$~m, which removes the effect of different successful detections.

\begin{table}[t]
	\centering
	\caption{\textbf{Per-interval results under a stricter $0.5$~m acceptance distance} (same matching rule, only the tolerance changes). Each cell reports F1 (precision / recall) in \%; the last column is the F1 margin over the re-implemented baseline.}
	\label{tab:supp_range_05}
	\scriptsize
	\setlength{\tabcolsep}{3pt}
	\begin{tabular}{lllcc}
		\toprule
		Range (m) & P2Lane & Re-impl. & $\Delta$F1 \\
		\midrule
		$0$--$20$ & 66.56 (67.49/65.65) & 56.68 (50.13/65.20) & $+9.88$ \\
		$20$--$40$ & 62.54 (63.87/61.27) & 58.16 (55.03/61.67) & $+4.38$ \\
		$40$--$60$ & 60.87 (63.11/58.78) & 58.96 (59.12/58.79) & $+1.91$ \\
		$60$--$80$ & 57.62 (63.74/52.57) & 54.60 (54.96/54.24) & $+3.02$ \\
		$80$--$100$ & 58.56 (78.30/46.77) & 57.04 (63.61/51.70) & $+1.52$ \\
		\midrule
		Overall & 58.57 (60.43/56.83) & 53.14 (50.03/56.66) & $+5.43$ \\
		\midrule
		Near $X/Z$ (m) & 0.173 / 0.075 & 0.181 / 0.076 & --- \\
		Far $X/Z$ (m) & 0.202 / 0.102 & 0.208 / 0.102 & --- \\
		\bottomrule
	\end{tabular}
\end{table}

\begin{table}[t]
	\centering
	\caption{\textbf{Common-lane (both-TP) elevation error.} For ground-truth lanes matched by both models under the same tolerance, we report the mean absolute $Z$ error over the common set; the value in parentheses is the error over each model's own true positives, given for reference.}
	\label{tab:supp_bothtp}
	\scriptsize
	\setlength{\tabcolsep}{4pt}
	\begin{tabular}{lcc}
		\toprule
		Tolerance & $1.5$~m & $0.5$~m \\
		\midrule
		Common lanes & $109{,}299$ & $106{,}812$ \\
		\midrule
		P2Lane $Z$ (m) & \textbf{0.0855} (0.0877) & \textbf{0.0804} (0.0835) \\
		Re-impl.\ $Z$ (m) & 0.0873 (0.0902) & 0.0816 (0.0852) \\
		\bottomrule
	\end{tabular}
\end{table}

Under a $0.5$~m tolerance the overall F1 difference grows from $+5.06$ to $+5.43$ points (Table~\ref{tab:supp_range_05}). P2Lane keeps a higher F1 in every interval, an overall precision difference of about $10$ points, and near-identical recall ($+0.17$ points). Table~\ref{tab:suppl_strict_th} extends the comparison to $1.0$~m and $0.25$~m, where the F1 advantage ranges from $+4.86$ to $+5.43$ points. At $1.5$~m the baseline has slightly higher recall ($65.58\%$ vs.\ $64.97\%$); the difference narrows at stricter thresholds.

\begin{table}[H]
	\centering
	\caption{\textbf{Performance under strict matching thresholds} on the OpenLane validation set. The margin over the re-implemented baseline is stable across tolerances and peaks at $0.5$~m.}
	\label{tab:suppl_strict_th}
	\setlength{\tabcolsep}{6pt}
	\resizebox{\columnwidth}{!}{
		\begin{tabular}{lcccc}
			\toprule
			Metric / Method & $1.5$~m & $1.0$~m & $0.5$~m & $0.25$~m \\
			\midrule
			\multicolumn{5}{l}{\textit{F1 score (\%)} $\uparrow$} \\
			Polar Baseline (Re-impl.) & 62.16 & 60.33 & 53.14 & 37.45 \\
			\textbf{P2Lane (ours)} & \textbf{67.22} & \textbf{65.58} & \textbf{58.57} & \textbf{42.31} \\
			Gain & $+5.06$ & $+5.25$ & $\mathbf{+5.43}$ & $+4.86$ \\
			\midrule
			\multicolumn{5}{l}{\textit{Precision (\%)} $\uparrow$} \\
			Polar Baseline (Re-impl.) & 59.08 & 57.04 & 50.03 & 34.56 \\
			\textbf{P2Lane (ours)} & \textbf{69.63} & \textbf{67.84} & \textbf{60.43} & \textbf{43.18} \\
			\midrule
			\multicolumn{5}{l}{\textit{Recall (\%)} $\uparrow$} \\
			Polar Baseline (Re-impl.) & \textbf{65.58} & \textbf{64.03} & 56.66 & 40.86 \\
			\textbf{P2Lane (ours)} & 64.97 & 63.47 & \textbf{56.83} & \textbf{41.47} \\
			\bottomrule
		\end{tabular}
	}
\end{table}

\section{Additional Robustness and Efficiency Analyses}
\label{sec:suppl_robust}

\paragraph{Test-Time Sensitivity to Radial Discretization.} Table~5 isolates the effect of different radial schedules during training. Here we make a different intervention: with P2Lane trained under its learned boundaries ($67.22\%$ F1), we replace $\{r_k\}$ at inference by $\Delta r \propto r^{\alpha}$ for $\alpha \in \{0, 1/3, 2/3, 1\}$ and keep all weights unchanged. All results use the full OpenLane validation set ($39{,}981$ frames). Uniform spacing produces the largest change: F1 falls from $67.22\%$ to $48.06\%$ and the near-range lateral error rises from $0.213$~m to $0.475$~m. Among the analytical schedules, the log-polar variant ($\alpha = 1$) is closest to the learned grid at $66.83\%$ F1, followed by the Bennett schedule ($\alpha = 2/3$) at $62.94\%$. These numbers measure the sensitivity of a trained model to its sampling grid; models retrained with each schedule are compared in Table~5.

\begin{table}[H]
	\centering
	\caption{\textbf{Zero-shot inference sensitivity of the converged P2Lane checkpoint} when substituting $\{r_k\}$ with analytical schedules $\Delta r \propto r^{\alpha}$ on OpenLane ($39{,}981$ frames, without retraining). The exponent $\alpha$ is given in parentheses; N/F denotes near ($0$--$40$~m) and far ($40$--$100$~m); F1, precision and recall are in \%.}
	\label{tab:supp_grid_swap}
	\scriptsize
	\setlength{\tabcolsep}{3pt}
	\begin{tabular}{lccccc}
		\toprule
		Schedule & F1 $\uparrow$ & Prec. $\uparrow$ & Rec. $\uparrow$ & $X_{\text{N/F}}$ $\downarrow$ & $Z_{\text{N/F}}$ $\downarrow$ \\
		\midrule
		Uniform (0) & 48.06 & 58.87 & 40.61 & 0.475/0.481 & 0.127/0.205 \\
		Power-law (1/3) & 53.99 & 62.71 & 47.39 & 0.402/0.418 & 0.112/0.175 \\
		Bennett (2/3) & 62.94 & 66.90 & 59.43 & 0.297/0.322 & 0.094/0.138 \\
		Log-polar (1) & 66.83 & 69.58 & 64.29 & 0.223/0.252 & 0.080/0.110 \\
		\textbf{Learned (ours)} & \textbf{67.22} & \textbf{69.63} & \textbf{64.97} & \textbf{0.213/0.243} & \textbf{0.078/0.108} \\
		\bottomrule
	\end{tabular}
\end{table}

\begin{figure*}[t]
	\centering
	\includegraphics[width=0.86\textwidth]{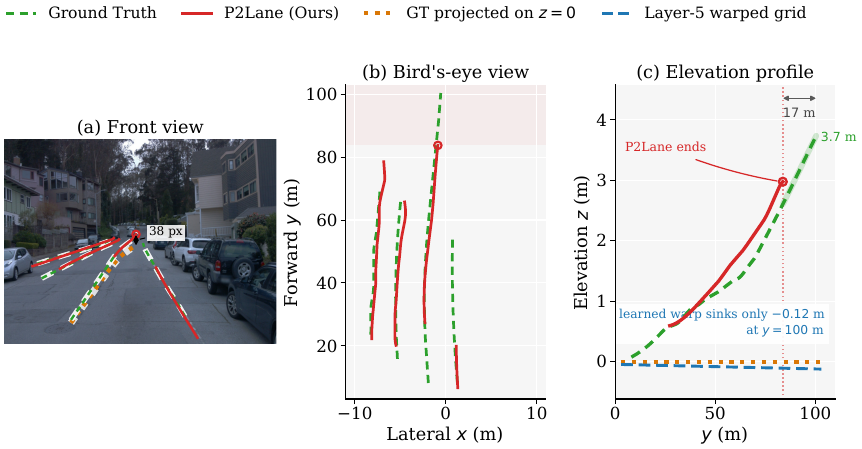}
	\caption{\textbf{Qualitative failure analysis on non-planar terrain (OpenLane \emph{Up \& Down}).} \textbf{(a)} Projecting the elevated ground truth onto the nominal $z=0$ plane (amber dotted) shifts it by $38$~px relative to the true 3D lane (green dashed); P2Lane (red) tracks the near/mid-range geometry ($0.15$~m mean lateral error). \textbf{(b)} Far-range visibility decay truncates the central prediction $17$~m before the endpoint (shaded). \textbf{(c)} The 2-DoF grid warp converges to a stable dataset-level offset ($-0.12$~m at $y=100$~m) without frame-wise jitter; as the sampling surface stays planar, steep relief leaves the grid below the true lane elevation.}
	\label{fig:supp_failure}
\end{figure*}

\paragraph{Confidence Threshold Sensitivity.} At their nominal thresholds P2Lane has higher precision than the re-implemented baseline ($69.63\%$ vs.\ $59.08\%$) and slightly lower recall ($64.97\%$ vs.\ $65.58\%$). Sweeping the inference confidence threshold from $0.30$ to $0.70$ for both models, P2Lane keeps an advantage of $+4.31$ to $+5.04$ F1 points (Table~\ref{tab:supp_conf_sweep}), with the largest gap at $\tau_{\text{conf}} = 0.30$.

\begin{table}[H]
	\centering
	\caption{\textbf{Confidence threshold sweep} on OpenLane ($39{,}981$ frames). Metrics are reported as F1 / Precision / Recall (\%). The baseline column is the fixed polar-grid baseline re-implemented in the same code base.}
	\label{tab:supp_conf_sweep}
	\scriptsize
	\setlength{\tabcolsep}{4pt}
	\begin{tabular}{cccc}
		\toprule
		Threshold $\tau_{\text{conf}}$ & P2Lane (F1 / P / R) & Re-impl.\ (F1 / P / R) & $\Delta$F1 \\
		\midrule
		0.3 & \textbf{67.20} / 69.75 / 64.82 & 62.16 / 59.08 / 65.58 & \textbf{+5.04} \\
		0.4 & \textbf{67.09} / 70.13 / 64.31 & 62.18 / 59.65 / 64.93 & \textbf{+4.91} \\
		0.5 & \textbf{66.86} / 70.62 / 63.48 & 62.12 / 60.28 / 64.07 & \textbf{+4.74} \\
		0.6 & \textbf{66.56} / 71.27 / 62.43 & 62.00 / 60.89 / 63.16 & \textbf{+4.56} \\
		0.7 & \textbf{66.16} / 72.07 / 61.15 & 61.85 / 61.52 / 62.19 & \textbf{+4.31} \\
		\bottomrule
	\end{tabular}
\end{table}

\paragraph{Module Parameter and Latency Breakdown.} Table~\ref{tab:supp_cost_breakdown} reports a leave-one-out analysis of module size and synchronous forward-pass latency on an RTX~5090 ($720 \times 960$ input, batch size $1$; median over $100$ runs). Module~R consists of $80$ learned radial-width scalars ($0.00008$~M) with no measurable timing cost. Module~Q adds no parameters and contributes $+1.52$~ms for the polar reference transformation. Relative to the all-off baseline the four modules add $+1.394$~M ($+2.7\%$) parameters and $+1.99$~ms under this profiling protocol, and the corresponding F1 increase is $5.60$ points in Table~4.

The timing measurements exclude autocast and post-processing. The deployed network takes $26.99$~ms per FP32 forward pass ($37.05$~FPS). Polyline decoding without NMS (quality filtering at $q \ge 0.8$, category selection, endpoint residual correction and polyline assembly) adds $0.63$~ms, for $27.62$~ms per image ($36.2$~FPS) end to end. The $42.7$~FPS ($23.42$~ms) of the main paper comes from a standalone throughput benchmark, so the two figures describe different measurement setups.

\begin{table}[H]
	\centering
	\caption{\textbf{Component-wise parameter and inference latency breakdown} on a single RTX~5090 ($720\times 960$, batch size $1$, median over $100$ iterations). $\Delta$ denotes the difference relative to the full component configuration.}
	\label{tab:supp_cost_breakdown}
	\scriptsize
	\setlength{\tabcolsep}{4pt}
	\begin{tabular}{lcccc}
		\toprule
		Configuration & Params (M) & $\Delta$Params & Latency (ms) & $\Delta$Latency (ms) \\
		\midrule
		Baseline (all off) & 50.75 & $-1.394$ & 24.73 & $-1.99$ \\
		w/o P & 52.08 & $-0.068$ & 26.55 & $-0.17$ \\
		w/o R & 52.15 & $+0.000$ & 26.73 & $+0.01$ \\
		w/o A & 50.82 & $-1.326$ & 26.35 & $-0.37$ \\
		w/o Q & 52.15 & $+0.000$ & 25.20 & $-1.52$ \\
		\textbf{Full (ablation)} & \textbf{52.15} & --- & \textbf{26.72} & --- \\
		\textbf{P2Lane (deployed)} & \textbf{52.18} & $+0.033$ & \textbf{26.99} & $+0.27$ \\
		\bottomrule
	\end{tabular}
	\vspace{2pt}
	\parbox{\linewidth}{\scriptsize \emph{Note:} The deployed model includes a lightweight auxiliary visibility-interval branch ($+0.033$~M) omitted in the component ablations. Latencies are synchronous FP32 network-forward times and exclude the $0.63$~ms polyline decoding step.}
\end{table}

\section{Qualitative Failure Analysis on Non-Planar Terrain}
\label{sec:suppl_failure}

Figure~\ref{fig:supp_failure} shows a failure case from the OpenLane \emph{Up \& Down} split, where the road rises to $z = 3.7$~m at $y = 100$~m. P2Lane reconstructs the near- and mid-range geometry of the three visible lanes with $0.15$~m mean lateral error, and two limitations appear at far range. First, representing the elevated ground-truth lane on the nominal $z = 0$ plane produces a $38$-pixel projection discrepancy. Second, the central predicted lane ends $17$~m before the annotated endpoint as visibility decreases.

The learned 2-DoF warp has limited ability to follow road elevation. In this example its layer-5 sampling surface is displaced by only $-0.12$~m at $y = 100$~m, so the warp behaves as a dataset-level extrinsic adjustment; on steep uphill sections the planar reference grid sits below the true lane elevation. This is the non-planar-terrain limitation discussed in Sec.~5.

\section{Additional Evaluation on Apollo 3D Synthetic}
\label{sec:suppl_apollo}

Apollo 3D Synthetic has camera intrinsics different from OpenLane's and provides the \textit{Balanced Scene}, \textit{Rare Subset} and \textit{Visual Variations} splits. Both P2Lane and the fixed polar-grid baseline are trained on the benchmark under the protocol of Sec.~4.2 ($100$ epochs) and evaluated on its official splits, so the comparison is within-dataset. The baseline scores ($96.9\%$, $96.7\%$ and $95.5\%$) summarized in Sec.~4.3 correspond to this same-source re-implementation.

\begin{table}[H]
	\centering
	\caption{\textbf{F1 score on the three Apollo 3D Synthetic scenarios} (\%). Both models are trained on the benchmark itself (100 epochs, training protocol of Sec.~4.2) and evaluated on its official splits.}
	\label{tab:supp_apollo}
	\scriptsize
	\setlength{\tabcolsep}{3pt}
	\begin{tabular}{lccc}
		\toprule
		Method & Balanced & Rare & Visual Var. \\
		\midrule
		Polar Baseline (Re-impl.) & 96.9 & 96.7 & 95.5 \\
		\textbf{P2Lane (ours)} & \textbf{97.6} & \textbf{98.2} & \textbf{97.5} \\
		\midrule
		Gain & $+0.7$ & $+1.5$ & $+2.0$ \\
		\bottomrule
	\end{tabular}
\end{table}

P2Lane improves F1 over the re-implemented baseline by $0.7$ points on \textit{Balanced Scene}, $1.5$ points on \textit{Rare Subset} and $2.0$ points on \textit{Visual Variations} (Table~\ref{tab:supp_apollo}). The largest gain is on \textit{Visual Variations}, which contains the strongest appearance and illumination changes. F1 is already high on this benchmark, so the differences are smaller in absolute terms than on OpenLane.

\section{Core Implementation}
\label{sec:suppl_code}

The released package contains reference implementations of the four modules and the two losses described above, extracted from our MMDetection3D-based codebase. The five files are meant to be read alongside the derivations: their imports follow the project tree and take the hyper-parameters from the configuration block of the full training code, so they run inside that codebase. Table~\ref{tab:supp_code} maps each file to the equations it implements. The complete training and evaluation code will be released upon acceptance.

\begin{table}[H]
	\centering
	\caption{\textbf{Code map.} Reference files of the four modules and the two losses, and the equations of Sec.~3 they implement.}
	\label{tab:supp_code}
	\scriptsize
	\setlength{\tabcolsep}{4pt}
	\begin{tabular}{ll}
		\toprule
		File & Implements \\
		\midrule
		\texttt{perspective\_encoding.py} & Module P, Eqs.~(2)--(5) \\
		\texttt{adaptive\_radial\_binning.py} & Module R, Eqs.~(6), (9)--(10) \\
		\texttt{adaptive\_angular\_agg.py} & Module A, Eqs.~(11)--(12) \\
		\texttt{polar\_query\_decoder.py} & Module Q, Sec.~3.5 \\
		\texttt{geometric\_losses.py} & $\mathcal{L}_{\text{proj}}$, Eq.~(16) \\
		\bottomrule
	\end{tabular}
\end{table}